\documentclass[11pt]{article}
\usepackage[preprint]{acl}
\usepackage{times,latexsym}
\usepackage[T1]{fontenc}
\usepackage[utf8]{inputenc}
\DeclareUnicodeCharacter{2212}{\ensuremath{-}}
\usepackage{microtype}
\usepackage{inconsolata}
\usepackage{amsmath,amssymb,graphicx,booktabs}
\usepackage{listings}
\lstdefinestyle{promptExcerpt}{basicstyle=\ttfamily\small,breaklines=true,breakatwhitespace=true,columns=fullflexible,keepspaces=true,showstringspaces=false,frame=single,framesep=4pt,xleftmargin=4pt,xrightmargin=4pt}

\newlength{\mainpanelheight}
\newlength{\comparisonfigureheight}
\makeatletter
\newcommand{\embeddedtablecaption}[2]{%
  \begingroup\def\@captype{table}\caption{#1}\label{#2}\endgroup}
\makeatother

\newcommand{\ours}{Ours}

\title{LLM-Guided Factor Evolution via Fertility-Aware Selection and Structured Program Variation}
\author{
  Ruitao Feng\textsuperscript{1}, Qinhong Lin\textsuperscript{2},
  Hongwei Mo\textsuperscript{3}, Yukun Chen\textsuperscript{2}\\
  \textbf{Zhongliang Yang\textsuperscript{2}, Linna Zhou\textsuperscript{2},
  Binjie Fei\textsuperscript{1}, Jiaqi Liu\textsuperscript{1}, Yu Li\textsuperscript{1}}\\[0.5ex]
  {\small \textsuperscript{1}Beijing Value Simplex Technology Co., Ltd. (entropyreduce.com), China}\\
  {\small \textsuperscript{2}Beijing University of Posts and Telecommunications (bupt.edu.cn), China}\\
  {\small \textsuperscript{3}Sa\"{\i}d Business School, University of Oxford (sbs.ox.ac.uk), United Kingdom}
}

\begin{document}
\raggedbottom
\maketitle

\begin{abstract}
Large language models can discover alpha factors by translating financial hypotheses into executable programs and revising them under evaluation feedback. However, two fundamental limitations constrain this evolution: fitness-based parent selection ignores lineage stagnation, concentrating effort on parents whose offspring plateau, and single-implementation proposals force enumeration of alternatives that joint search could resolve. We address them with two components. Fertility-aware lineage selection combines a lineage-trajectory prior with Beta--Bernoulli estimates of offspring improvement and a recoverable reuse discount, allocating evolution to parents whose offspring improve. Joint VariantTree Search lets the language model declare code alternatives that a local optimizer resolves jointly with numerical parameters, and later generations inherit the winning program. Across 40 seed factors, the mean best information-coefficient-based score rises from 0.1377 to 0.4593, every endpoint improves, and removing either component lowers performance. In 2017--2024 portfolio backtests, our method attains 21.02\% annualized return on CSI300 and 6.44\% on CSI500, exceeding the strongest compared method by 3.83 and 0.88 percentage points.
\end{abstract}

\begin{figure*}[!t]
\centering
\includegraphics[width=\linewidth,trim=0 38 0 28,clip]{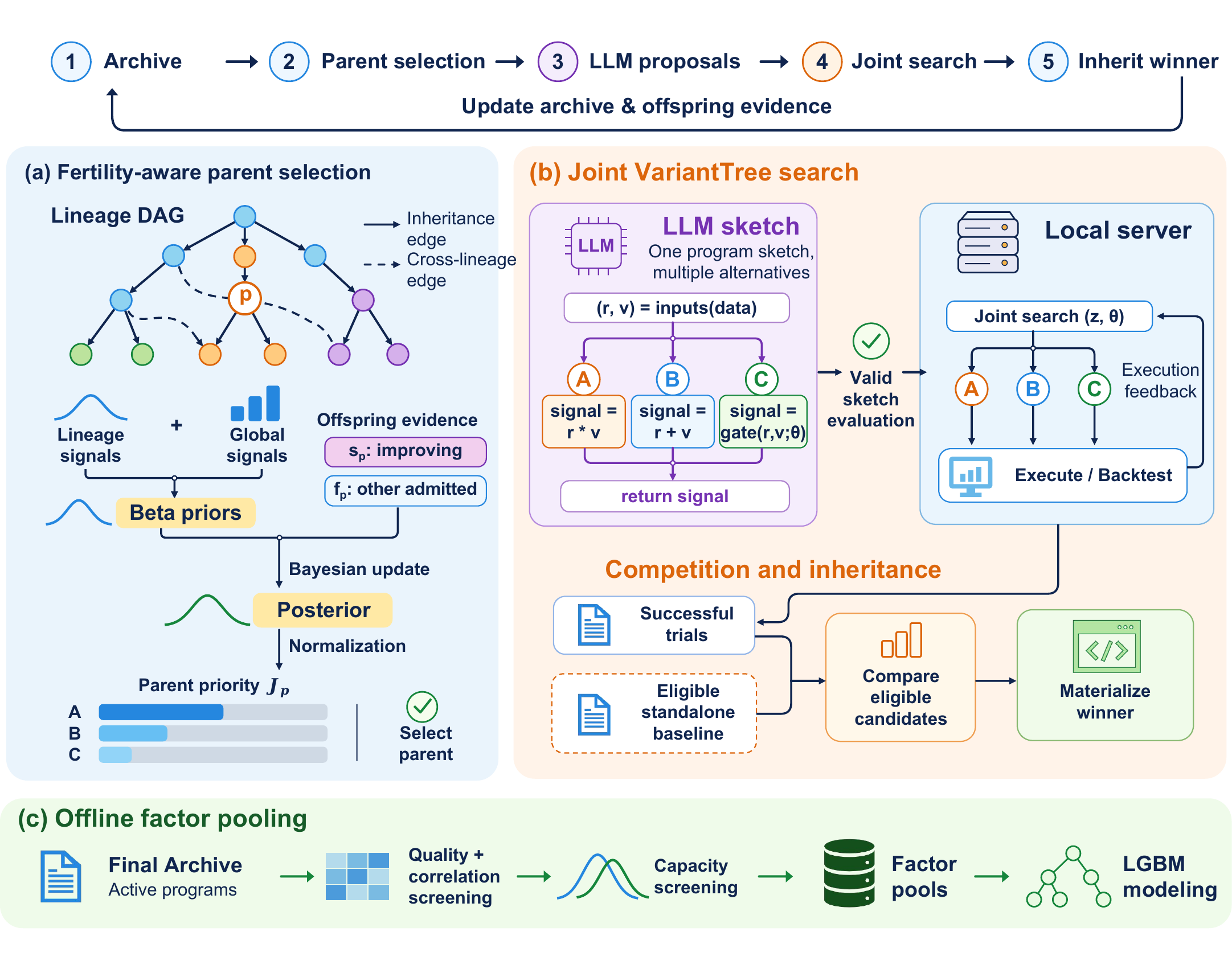}
\caption{Framework overview. Top: one evolution iteration. (a) Lineage priors and admitted-child outcomes ($s_p$, $f_p$) yield a posterior; the parent with the highest priority $J_p$ is selected (Section~\ref{sec:parent-selection}). (b) For each idea, the LLM declares a sketch with alternatives; a local optimizer searches code choices $z$ and parameters $\theta$ by execution, and the winner is materialized for inheritance (Section~\ref{sec:variant-tree}). (c) Offline pooling screens the final archive for LightGBM modeling (Section~\ref{sec:retention}).}
\label{fig:architecture}
\end{figure*}

\section{Introduction}
\label{sec:introduction}
Quantitative factor discovery seeks signals relating observable asset characteristics to subsequent returns \citep{fama1992cross}. Representing factors as executable programs opens a large search space, yet each candidate must be proposed, implemented, and evaluated on market data before its value is known.

Large language models make this discovery practical by generating executable code from financial hypotheses and refining it through evaluation \citep{liu2025cogalpha,li2025rdagent,han2026quantaalpha,lin2026factorengine}. When such programs are reused as parents, discovery becomes iterative evolution that repeatedly selects which parent to extend and how to revise it. However, both decisions face challenges that existing methods leave unresolved.

Selecting parents by fitness, or by subtree-mean fitness in tree search \citep{kocsis2006bandit,lin2026factorengine}, ignores which lineages sustain improvement. This risks concentrating effort on early winners whose offspring plateau, while temporarily low-fitness lineages that could recover remain unexplored. Our fertility-aware lineage selection tracks which lineages sustain improvement through Beta--Bernoulli updates on offspring outcomes and lineage-trajectory priors, allocating evolution budget to parents with continued potential.

A proposal with one fixed implementation leaves other ways to express its financial hypothesis unexplored, even when its numerical parameters are optimized. Exploring those alternatives as separate revisions consumes LLM generation budget on choices that local execution could resolve. Our Joint VariantTree Search lets the language model declare alternative code fragments and their parameters within one proposal. Joint optimization then selects the winning program for the next generation. Figure~\ref{fig:architecture} connects this local search with fertility-aware parent selection and offline pooling.

Our main contributions are summarized as follows:

\begingroup
\setlength{\leftmargini}{1em}
\setlength{\topsep}{3pt}
\begin{itemize}
\setlength{\itemsep}{1pt}
\setlength{\parsep}{0pt}
\item \textbf{Fertility-Aware Lineage Selection.} We track which lineages sustain improvement through Beta--Bernoulli updates on offspring outcomes and lineage-trajectory priors, allocating evolution budget to parents with continued potential instead of early winners that plateau.
\item \textbf{Joint VariantTree Search.} We let the language model propose conceptual alternatives as local code families instead of separate revisions, resolving implementation choices jointly with parameters and avoiding enumeration that wastes generation budget.
\item \textbf{Gains in Factor Evolution and Portfolio Performance.} Across 40 seed factors, mean best IC-based score rises from 0.1377 to 0.4593, above both single-component variants. In 2017--2024 portfolio backtests, our method achieves 21.02\% annualized return in CSI300, 3.83 pp above the strongest compared method, and 6.44\% in CSI500, 0.88 pp above the strongest compared method.
\end{itemize}
\endgroup

\section{Related Work}
\label{sec:related-work}
Prior work on automated factor discovery spans search-based mining, LLM-driven generation, and evolutionary approaches. Within each paradigm, we distinguish formula-level from program-level representations and examine how parent selection strategies handle reuse.

\subsection{Alpha Mining without Language Models}
\label{sec:related-nonllm}
Without language models as generators, alpha mining relies on two families of methods. Evolutionary approaches vary symbolic candidates directly: AutoAlpha evolves formulaic factor expressions \citep{zhang2020autoalpha}, and financial AlphaEvolve evolves operation sequences \citep{cui2021alphaevolve}. Learning-based approaches instead train a generator: AlphaGen uses reinforcement learning with a combination-level reward \citep{yu2023generating}, and AlphaForge couples a generative--predictive network with dynamic factor combination \citep{shi2025alphaforge}. Both families largely operate within a fixed operator grammar and do not exploit semantic priors about market mechanisms, which motivates language models as generators.

\subsection{LLM-driven Factor Discovery}
\label{sec:related-discovery}
LLM-driven discovery uses evaluation feedback as context for the next hypothesis rather than as the state of an explicit search. AlphaAgent generates formulaic expressions and regularizes them for structural originality \citep{tang2025alphaagent}, while R\&D-Agent-Quant writes executable factor code and feeds joint factor--model evaluation back into later research rounds \citep{li2025rdagent}. QuantAgent frames factor discovery as multi-agent debate with self-reflection \citep{wu2024quantagent}, and FinAgent integrates retrieval-augmented generation with execution feedback \citep{zhang2024finagent}. These methods organize search around an iterative research trajectory, using the LLM's context window to accumulate insights. These trajectory-based methods excel at incorporating narrative feedback but do not track lineage dynamics or allocate effort based on offspring outcomes.

\subsection{LLM-guided Factor Evolution}
\label{sec:related-evolution}
LLM-guided evolution maintains a persistent archive and selects parents from it for mutation or recombination, so lineage and evaluation scores become part of the search state. FunSearch, EoH, ReEvo, and AlphaEvolve establish this paradigm for general program search \citep{romeraparedes2024funsearch,liu2024eoh,ye2024reevo,novikov2025alphaevolve}. In factor mining, QuantaAlpha evolves formula-level trajectories through mutation and crossover \citep{han2026quantaalpha}, CogAlpha evolves executable programs \citep{liu2025cogalpha}, and FactorEngine uses macro--micro co-evolution with LLM-proposed logic families and Bayesian instantiation \citep{lin2026factorengine}. TreEvo and AlphaSchema refine the hypothesis level through tree-structured thoughts and trading-semantic plans \citep{ren2025treevo,yi2026alphaschema}, yet code structure is typically fixed within each proposal, with numerical parameters optimized separately. EvoLattice keeps implementation alternatives in a persistent graph shared across generations \citep{yuksel2025evolattice}, but alternatives accumulate in the archive and lack execution-guided resolution within proposals.

\subsection{Parent Selection and Search Allocation}
\label{sec:related-allocation}
Parent selection decides which evaluated candidate receives the next evolution opportunity. Fitness-based methods allocate effort through confidence bounds \citep{kocsis2006bandit}, subtree-mean fitness \citep{lin2026factorengine}, or backtest feedback \citep{shi2025navigating}. Offspring-based methods credit parents for what their children achieve, such as entering quality-diversity collections or improving under sparsity constraints \citep{cully2018qualitydiversity,guo2026alphaprobe,yu2026alphamemo}. Concentration control discounts repeated parent use or stratifies budgets across lineages \citep{lange2026shinkaevolve,liu2026lineageevo}. Existing selectors typically use one form of evidence—fitness, offspring outcomes, or reuse control—but do not integrate lineage-trajectory priors with Bayesian offspring updates and recoverable allocation.

\section{Method}
\label{sec:method}
\subsection{Problem Formulation}
\label{sec:formulation}
Let $X_{t-L+1:t}\in\mathbb{R}^{N\times L\times M}$ denote $M$ market-feature channels for $N$ assets over a lookback window of length $L$ ending at day $t$. A programmatic factor $p$ is an executable program with fixed input/output schemas and no access to data after $t$; it maps each window to cross-sectional scores $r_t=p(X_{t-L+1:t})\in\mathbb{R}^{N}$. Let $\mathrm{IC}_t$ and $\mathrm{RankIC}_t$ be the daily cross-sectional Pearson and Spearman correlations between $r_t$ and the target returns (Section~\ref{sec:data}). Averaging yearly means and information ratios over the evolution window, the fitness is
\begin{equation}
\begin{split}
 S(p)=\frac{1}{4}\big(&10\cdot\overline{|\mathrm{IC}|}+\overline{\mathrm{ICIR}}\\
 &+10\cdot\overline{|\mathrm{RankIC}|}+\overline{\mathrm{RankICIR}}\big),
\end{split}
\label{eq:score}
\end{equation}
where the coefficient 10 on the mean IC terms matches their scale to the information ratios, and overline denotes averaging over years. Factor mining seeks
\begin{equation}
 p^\star\in\operatorname*{arg\,max}_{p\in\mathcal{P}} S(p)
 \label{eq:mining-objective}
\end{equation}
over the space $\mathcal{P}$ of contract-satisfying programs.

We approximate Eq.~\eqref{eq:mining-objective} by LLM-guided evolution: each run starts from one seed factor with its own archive $\mathcal{A}_k$. Iteration $k$ selects a factor from $\mathcal{A}_k$ as the parent $p$, requests an LLM revision, resolves it into child factors by execution, and admits each $(p',S(p'))$ to $\mathcal{A}_{k+1}$. After $K$ iterations, a pool $\mathcal{R}\subseteq\mathcal{A}_K$ is passed to downstream modeling. This raises three decisions: which parent to select, how to resolve code and parameters, and which factors to retain. We address them with fertility-aware lineage selection (Section~\ref{sec:parent-selection}), Joint VariantTree Search (Section~\ref{sec:variant-tree}), and quality-controlled pooling (Section~\ref{sec:retention}).

\subsection{Fertility-Aware Lineage Selection}
\label{sec:parent-selection}
Fitness-based parent selection concentrates budget on a few top lineages that may plateau. We track improvement potential through lineage history and offspring outcomes, with recoverable reuse control.

\paragraph{Lineage prior and Bayesian updates.}
Fertility $F_p$ captures three signals from the root-to-parent chain: lineage sustainability (recency of the historical best), recovery capability (average gain from the worst), and overall quality (mean score along the path). Specifically,
\begin{equation}
F_p=z_{\mathrm{sust}}+z_{\mathrm{recov}}+z_{\mathrm{qual}},
\label{eq:fertility}
\end{equation}
where each $z$ term standardizes one signal over all programs in the archive (Appendix~\ref{app:selector}). The prior $m_p$ combines a shared baseline $b$---the archive-wide rate of admitted children that improve their parent, initialized to 0.5---with the parent's fertility $F_p$:
\begin{equation}
 m_p=\sigma\!\left(\operatorname{logit}(\widetilde b)+0.5F_p\right),
\end{equation}
where $\widetilde b=\operatorname{clip}(b,10^{-6},1-10^{-6})$. We model offspring improvement as a Beta--Bernoulli conjugate pair: each admitted child (one that executes successfully and produces a valid score) provides a Bernoulli trial of whether it improves on the parent, $S(p_j)>S(p)$. The conjugate Beta prior lets us treat the lineage prior $m_p$ as $\kappa$ pseudo-observations: when a parent has few children, the posterior stays near $m_p$; as children accumulate, it moves toward the observed success rate. Let $s_p,f_p$ count successes and failures. The posterior mean with strength $\kappa$ is
\begin{equation}
 \pi_p=\mathbb E[\eta_p\mid\mathcal D_p]=\frac{\kappa m_p+s_p}{\kappa+s_p+f_p},
\label{eq:posterior}
\end{equation}
where $\eta_p$ is the latent success rate; with no admitted children, $\pi_p=m_p$. Each admitted child contributes one observation, including several children from one iteration; rejected proposals and empty iterations contribute none. The lineage prior updates as the archive grows.

\paragraph{Recoverable allocation.}
Each iteration selects the parent with the highest priority $J_p$. To prevent concentrating the budget on one lineage, we discount priority after productive reuse and let it recover over time. Since $p$ entered the archive, let $v_p$ count iterations that produced at least one admitted child of $p$, and $n_p$ count the remaining elapsed iterations. Priority combines improvement potential $\pi_p$ with a discount on repeated use:
\begin{equation}
 J_p=\pi_p\,\alpha^{u_p},\quad u_p=\max(0,v_p-n_p/\beta),
\label{eq:selector}
\end{equation}
where $\alpha<1$ discounts productive reuse and $\beta>0$ controls recovery speed. Implementation details appear in Appendix~\ref{app:selector}.

\begin{figure*}[!t]
\centering
\includegraphics[width=\linewidth]{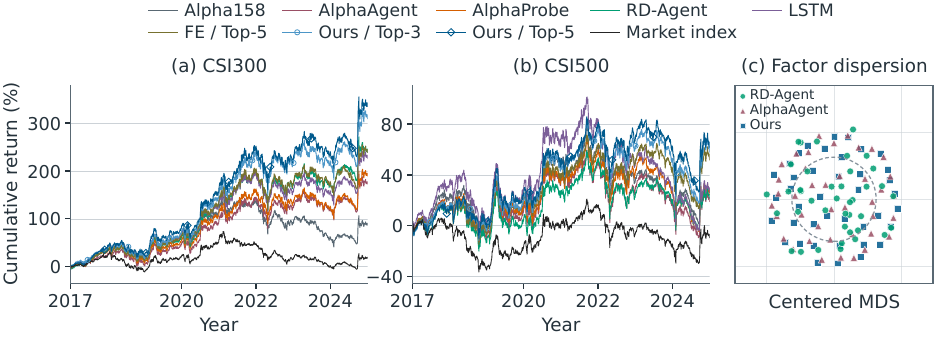}
\caption{Portfolio performance and factor-pool dispersion. (a,b) Cumulative net strategy returns in CSI300/CSI500, January 2017--December 2024; dark-gray lines are market indices. (c) MDS embeddings of three CSI300 factor collections on $1-|\rho|$ distances. RoG (radius of gyration) measures within-collection dispersion; larger RoG indicates greater diversity.}
\label{fig:main-results}
\par\medskip
\centering
\begingroup\scriptsize\setlength{\tabcolsep}{3pt}
\resizebox{\linewidth}{!}{%
\begin{tabular}{@{}l*{8}r@{\hspace{4.5pt}\vrule width 0.8pt\hspace{4.5pt}}*{8}r@{}}
\toprule
 & \multicolumn{8}{c@{\hspace{4.5pt}\vrule width 0.8pt\hspace{4.5pt}}}{CSI300} & \multicolumn{8}{c}{CSI500} \\
\cmidrule(lr){2-9}\cmidrule(l){10-17}
Method / pool & IC & ICIR & RankIC & RankICIR & AR & $|$MDD$|$ & IR & SR & IC & ICIR & RankIC & RankICIR & AR & $|$MDD$|$ & IR & SR \\
\midrule
Alpha158 & 0.0343 & 0.2687 & 0.0321 & 0.2506 & 8.47 & 42.98 & 0.8271 & 0.3969 & 0.0296 & 0.2557 & 0.0397 & 0.3509 & 3.08 & 44.62 & 0.7364 & 0.1404 \\
AlphaAgent & 0.0306 & 0.2205 & 0.0269 & 0.1973 & 13.92 & 26.83 & 1.2408 & 0.6459 & 0.0243 & 0.1922 & 0.0415 & 0.3337 & 2.29 & 43.26 & 0.5559 & 0.1010 \\
AlphaProbe & 0.0341 & 0.2646 & 0.0274 & 0.2158 & 14.80 & 27.63 & 1.3758 & 0.6787 & 0.0282 & 0.2221 & 0.0455 & 0.3608 & 2.87 & 43.44 & 0.6591 & 0.1260 \\
RD-Agent & 0.0345 & 0.2728 & 0.0274 & 0.2624 & 17.19 & 28.19 & 1.6704 & 0.8046 & 0.0186 & 0.1972 & 0.0171 & 0.3358 & 2.60 & 39.43 & 0.5639 & 0.1156 \\
LSTM & 0.0354 & 0.2624 & 0.0306 & 0.2349 & 16.61 & 28.46 & 1.5933 & 0.7667 & 0.0324 & \textbf{0.2999} & 0.0254 & 0.2383 & 3.08 & 52.29 & 0.6854 & 0.1288 \\
FE / Top-5 & 0.0349 & 0.2399 & 0.0409 & 0.2386 & 17.16 & 28.96 & 1.6824 & 0.7987 & 0.0340 & 0.2159 & 0.0945 & \textbf{0.3949} & 5.56 & 34.73 & 1.0090 & 0.2470 \\
\ours{} / Top-3 & 0.0412 & 0.2710 & 0.0433 & 0.2544 & 20.08 & 26.70 & 1.8867 & 0.9198 & 0.0334 & 0.2157 & 0.0866 & \textbf{0.3949} & 6.10 & 35.84 & 1.1058 & 0.2776 \\
\ours{} / Top-5 & \textbf{0.0427} & \textbf{0.2830} & \textbf{0.0456} & \textbf{0.2636} & \textbf{21.02} & \textbf{26.28} & \textbf{2.0493} & \textbf{0.9748} & \textbf{0.0397} & 0.2097 & \textbf{0.1511} & 0.3908 & \textbf{6.44} & \textbf{32.82} & \textbf{1.1280} & \textbf{0.2927} \\
\bottomrule
\end{tabular}}
\endgroup
\embeddedtablecaption{Portfolio performance comparison across eight method/pool configurations, January 2017--December 2024 (1,943 trading days). Our method uses Top-3/Top-5 factors per seed after correlation deduplication (Section~\ref{sec:portfolio}). Bold: best in column. AR and $|$MDD$|$ are percentages; other metrics are dimensionless.}{tab:table_main_result}
\end{figure*}

\subsection{Joint VariantTree Search}
\label{sec:variant-tree}
Standard approaches commit each revision to one implementation or optimize code and parameters separately. Following program sketching \citep{solarlezama2013programsketching}, we instead let the LLM propose a local implementation space whose alternatives and numerical parameters are resolved jointly by execution. A \emph{VariantTree} holds alternatives within one proposal, while the outer lineage links concrete programs across generations. For example, a normalized return $r$ and volume ratio $v$ can be combined multiplicatively ($r\cdot v$), additively ($r+v$), or through a gate that uses $r$ only when $v$ exceeds threshold $\tau$. These choices treat volume as signal strength, an independent signal, or confirmation, respectively. Joint search compares implementations and parameter settings, providing feedback for later proposals.

\paragraph{Conditional implementation space.}
A proposal $q$ declares parent-code fragments and alternative replacements at the abstract-syntax-tree level, supporting both subexpressions and multistatement computations. A structural choice $z\in\mathcal Z_q$ selects one alternative per fragment and yields complete code $C_q(z)$. Because alternatives can introduce different parameters, the parameter domain $\Theta_q(z)$ depends on $z$: the gated branch above adds threshold $\tau$, while the other branches do not. The prompt requests one fragment with two or three alternatives, at most one binary subchoice, and numerical ranges (Appendix~\ref{app:prompts}).

\paragraph{Execution-guided joint search.}
Resolution proceeds in two phases. Phase~1 evaluates the proposal at its declared defaults, mainly to detect and repair errors; a valid score admits Phase~2. The builder then constructs each complete program and validates it syntactically, pruning invalid combinations before execution, and Phase~2 maximizes fitness over code choices and their parameters jointly:
\begin{equation}
 \max_{z\in\mathcal Z_q,\,\theta\in\Theta_q(z)} S\!\left(C_q(z),\theta\right)
\label{eq:joint-space}
\end{equation}
in one conditional space \citep{swersky2014raiders}: finite domains within the budget are enumerated, and larger ones are searched by Optuna/TPE \citep{akiba2019optuna,bergstra2011algorithms}, without further LLM calls.

\paragraph{Concrete inheritance.}
The inherited winner is the highest-fitness program among the successful Phase~2 trials and the Phase~1 baseline, so joint search never returns a program worse than the proposal as written. Admission does not require improving on the outer parent. Materialization writes the winning code and parameter values into a concrete program, stored in the archive with its fitness and provenance, where it may serve as a later parent. Section~\ref{sec:case-study} traces this inheritance through successive revisions.

\begin{figure*}[!t]
\centering
\includegraphics[width=\linewidth]{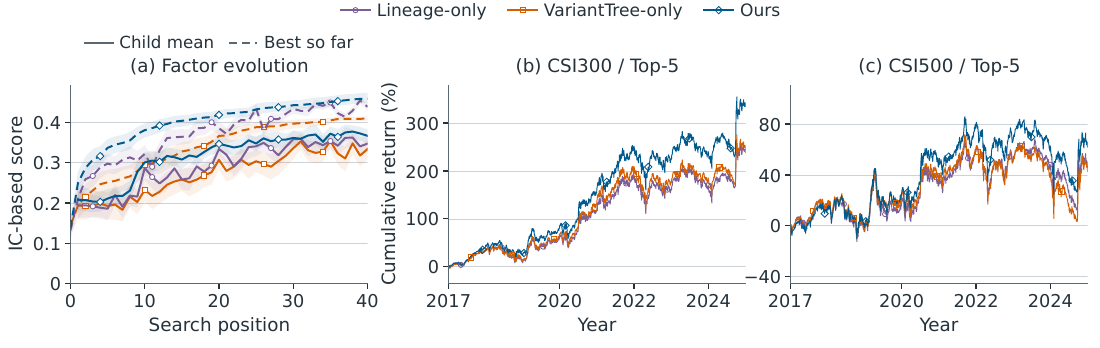}
\caption{Component ablation: fertility-aware lineage selection and Joint VariantTree Search. (a) IC-based scores during factor evolution (2000--2014); solid lines show child means, dashed lines show best-so-far trajectories, and bands indicate 95\% bootstrap confidence intervals across 40 seeds. (b,c) Cumulative net portfolio returns for Top-5 pools in CSI300/CSI500, January 2017--December 2024.}
\label{fig:ablation}
\end{figure*}

\subsection{Quality-Controlled Offline Pooling}
\label{sec:retention}
Across seeds, the final archives accumulate thousands of factors, many with highly correlated signals. Passing all of them to downstream portfolio construction is computationally expensive and can degrade performance. We select a compact pool that balances predictive power and diversity.

We employ dynamic performance-redundancy greedy selection. First, candidates from the final archive $\mathcal{A}_K$ are filtered by a minimum quality threshold and sorted by descending score $S$. Each candidate is then compared sequentially with already-retained factors and rejected if its absolute correlation, computed on the asset--date pairs where both factors produce valid scores, exceeds a threshold with any retained factor. A capacity bound limits the number retained per seed. The retained pool $\mathcal{R}\subseteq\mathcal{A}_K$ is passed to downstream modeling with fixed parameters.

\section{Experimental Setup}
\label{sec:setup}

\subsection{Data and Seed Initialization}
\label{sec:data}
Factor programs use only daily Qlib price and volume inputs; portfolio evaluation uses CSI300 and CSI500 constituents \citep{yang2020qlib}. Factor evolution uses only 2000--2014. The LightGBM prediction model uses annual walk-forward windows (8-year training, 1-year validation, 1-year test): for each test year from 2017--2024, the preceding year serves as validation and the eight years before it as training data. Portfolio backtests cover January 2017--December 2024 (1,943 trading days). The return target is the next-day open-to-open return: a signal computed on day $d$ predicts the return from day $d+1$ open to day $d+2$ open.

The 40 seed factors are generated by a reflective factor inspiration agent system \citep{lin2026factorengine} from research reports published in 2022--2023. This process uses the reports as conceptual inspiration without requiring exact replication of their original factor specifications (Appendix~\ref{app:seed-initialization}).

\subsection{Baselines}
\label{sec:baselines}
\textbf{Alpha158} \citep{yang2020qlib} provides a no-generation baseline; an \textbf{LSTM} baseline adds LSTM-extracted temporal features to Alpha158 in LightGBM. \textbf{AlphaAgent} \citep{tang2025alphaagent}, \textbf{AlphaProbe} \citep{guo2026alphaprobe}, \textbf{RD-Agent} \citep{li2025rdagent}, and \textbf{FactorEngine} \citep{lin2026factorengine} represent recent LLM-based factor generation; we re-run all four from released source under a common protocol. Our results differ from those reported in the original papers, which use different seed sets, evaluation metrics, and transaction-cost models.

\subsection{Implementation Details}
\label{sec:impl}
Our method runs Gemini 2.5 Pro for 40 iterations per seed on all A-share market constituents; additional LLM comparisons appear in Appendix~\ref{app:llm}. For each selected parent, the prompt requests three revision ideas, with implementation choices resolved by joint search. Fertility-aware lineage selection uses $\kappa=5$, $\alpha=0.95$, and $\beta=3$. Offline pooling retains factors with $S>0.3$, rejects any whose pooled $|\rho|$ with a kept factor exceeds 0.8, and admits at most 20 per seed. VariantTree search permits 40 unique Phase~2 executions (distinct $(z,\theta)$ combinations) per proposal (Appendix~\ref{app:selector}). All hyperparameters were fixed in advance or set in preliminary runs on 2000--2014; none was chosen using 2017--2024 data. Evolution runs use random-number seed 42.

\subsection{Portfolio Construction and Trading}
\label{sec:portfolio}
\paragraph{Factor pools.} Portfolio pools come from a separate cohort of 40 evolution runs per market, with each of the 40 seeds evolved independently. From each seed's offline pool $\mathcal R$ (Section~\ref{sec:retention}), we take the top $k\in\{3,5\}$ factors by $S$. The union is then deduplicated across seeds by iterating through factors in descending $S$ order and filtering out any whose absolute pooled Pearson correlation with a retained factor exceeds 0.8.

\paragraph{Prediction model.} Top-$k$ factors from each seed augment Alpha158 features for LightGBM prediction. For each market, the model is refitted annually using the rolling windows specified in Section~\ref{sec:data}.

\paragraph{Trading.} Backtests are long-only and roll daily: each day opens an equally weighted batch of the 50 highest-scored stocks and closes it after five days, so five overlapping batches hold capital. Trades pay 1.5 bp commission per side, 5 bp stamp duty on sales, 8 bp slippage, and respect $\pm$10\% price limits, 100-share lots, and a 10\% volume cap. Benchmarks are CSI300 and CSI500 indices. Metrics cover 1,943 trading days and annualize with 252 days.

\subsection{Metrics}
\label{sec:metrics}
Evolution progress is measured by the IC-based score $S$ (Eq.~\ref{eq:score}) on 2000--2014, with the target of Section~\ref{sec:data}. Portfolios report the IC, ICIR, RankIC, and RankICIR of model predictions, together with annualized return (AR), maximum drawdown (MDD), information ratio (IR), and Sharpe ratio (SR).

\paragraph{Statistical analysis.} Evolution curves show seed-level means; confidence intervals are 95\% percentile bootstrap intervals (2,000 resamples) paired across configurations.

\section{Results}
\label{sec:results}

\subsection{Portfolio Performance and Signal Diversity}
\label{sec:portfolio-results}
\ours{} Top-5 achieves the highest annualized return in both markets (Table~\ref{tab:table_main_result}, Figure~\ref{fig:main-results}(a,b)): 21.02\% in CSI300, 3.83 pp above the strongest compared method (RD-Agent), and 6.44\% in CSI500, 0.88 pp above FE Top-5. In CSI300 it also has the lowest absolute MDD (26.28\%) and the highest IC, ICIR, IR, and SR. Both \ours{} pools exceed Alpha158 alone by 11.61--12.55 pp in CSI300 and 3.02--3.36 pp in CSI500, and Top-5 leads Top-3 in both markets.

Figure~\ref{fig:main-results}(c) compares CSI300 Top-5 collections, each screened to 40 factors and independently embedded by metric MDS on $1-|\rho|$ distances. Centering without rescaling permits comparison of within-collection spread, measured by radius of gyration. Our method has the largest dispersion in factor outputs, complementing the program-space analysis in Section~\ref{sec:joint}. Appendix~\ref{app:landscape} gives the embedding and dispersion definitions.

\subsection{Evolution Progress and Component Ablation}
\label{sec:main-results}
The mean best IC-based score of our method rises from 0.1377 to 0.4593 (+0.3216 across 40 iterations), with all 40 endpoints improving over their roots. Mean child score increases from 0.2080 at iteration 1 to 0.3668 at iteration 40 (Figure~\ref{fig:ablation}(a)).

\paragraph{Component ablation.} We ablate the two evolution components on the same 40 seeds, 40 iterations, 2000--2014 window, yearly aggregation, and portfolio protocol. VariantTree-only replaces fertility-aware selection with the UCT-normalized fitness-weighted sampling of the base framework; Lineage-only keeps fertility-aware selection without VariantTree. Comparing each variant with our full method isolates the contribution of the removed component.

Both single-component variants underperform the full method in evolution scores (Figure~\ref{fig:ablation}(a)): VariantTree-only reaches mean best score 0.4101 and Lineage-only 0.4389, versus 0.4593 for \ours{}. Removing either component also lowers Top-5 annualized returns by 3--4 percentage points in CSI300 and 1--2 points in CSI500 (Figure~\ref{fig:ablation}(b,c)), showing that both mechanisms contribute to evolution and portfolio performance. Appendix~\ref{app:backtest-results} reports Top-3 results for the ablations.

\begin{figure}[!t]
\centering
\includegraphics[width=\linewidth]{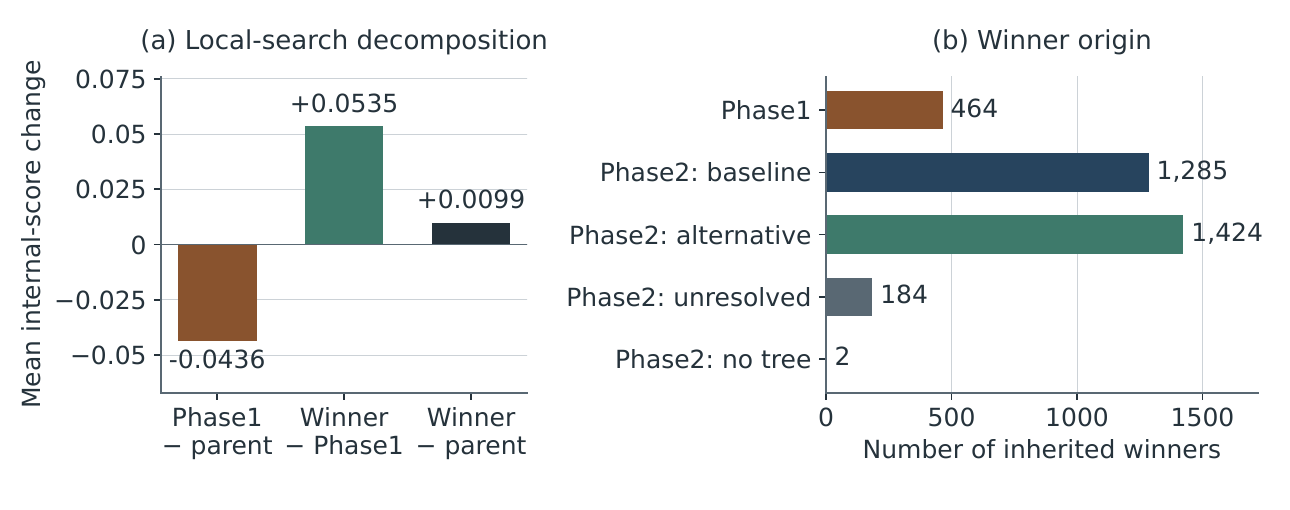}
\caption{Joint VariantTree Search on 3,359 admitted proposals. Left: mean score changes from parent to Phase~1 baseline and from baseline to final winner, with net change. Right: winner origins, distinguishing baseline-preserving and alternative code by exact matching; Phase~1-only and unresolved outcomes are shown separately.}
\label{fig:joint}
\end{figure}

\subsection{Search Dynamics and Program Evolution}
\label{sec:joint}
\paragraph{Resolving proposals.} As evolution progresses, parent programs accumulate improvements from earlier search, making further gains harder to achieve. Among 3,359 admitted proposals, most newly proposed revisions score below their own parents at the initial evaluation (Phase~1), with a mean proposal-minus-parent score difference of −0.0436. VariantTree expands each proposal into multiple implementations and jointly optimizes their numerical parameters, recovering +0.0535 and achieving a net improvement of +0.0099 over the parent (Figure~\ref{fig:joint}, left).

Alternative implementations supply 42\% of inherited winners, compared with 38\% for baseline-preserving code, demonstrating their substantial contribution to the selected programs (Figure~\ref{fig:joint}, right). A separate comparison includes only the 3,085 proposals with successful Phase~2 trials in both categories and an identifiable baseline. The best alternative beats the best baseline in 1,552 pairs and loses in 1,533. These outcomes motivate choosing an implementation separately for each proposal: expanding the candidate space supplies useful winners even though neither category consistently dominates. Appendix~\ref{app:trials} gives the classification and trial counts.

\paragraph{Local changes and record gains.} Admitted-child differences include local search, unlike the Phase~1 differences above. Their mean is negative at aligned positions 10--40, while the mean best-so-far gain remains positive at every position: occasional record improvements sustain progress even when many revisions underperform their parents (Appendix~\ref{app:local}).

\begin{figure}[!t]
\centering
\includegraphics[width=\linewidth]{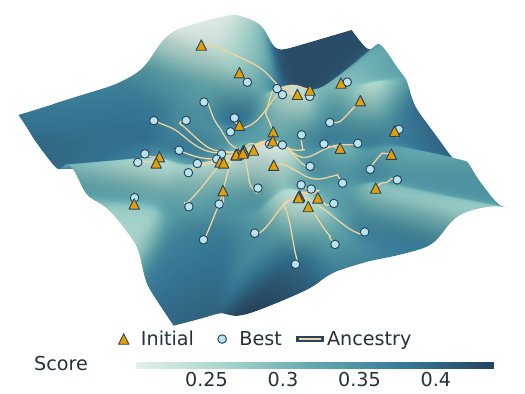}
\caption{Evolution trajectories for forty seed lineages. Orange triangles mark seed factors (roots), pale cyan circles mark best descendants, and lines trace ancestry. Horizontal axes project code and numerical parameters into two dimensions; vertical axis shows smoothed negative IC-based score, with darker terrain indicating higher estimated fitness.}
\label{fig:landscape}
\end{figure}

\paragraph{Evolution trajectories.} Figure~\ref{fig:landscape} shows how the program population changes across 40 lineages. Distances are measured in a shared representation of code and parameters before projection. Mean pairwise distance increases from 0.27 among seeds to 0.67 among their best descendants, indicating greater population dispersion. For 33 of 40 lineages, the seed-to-best-descendant distance is below the median inter-seed distance. The population therefore becomes more dispersed while most best descendants remain local relative to the separation between seeds. Appendix~\ref{app:landscape} specifies the representation and terrain construction.

\subsection{Case Study: Program Variation and Inheritance}
\label{sec:case-study}
Table~\ref{tab:case-study-trajectory} traces four generations from a scaled return-surprise seed. The revisions change the reference used to measure return movements, their interaction with overnight information, and their scaling. Generation~1 selects cross-sectional median demeaning over mean demeaning and z-score normalization, raising the score from 0.191 to 0.323. The chosen centering rule becomes part of the parent for the next revision.

\begin{table}[htbp]
\centering
\footnotesize\setlength{\tabcolsep}{3pt}
\begin{tabular}{@{}cp{0.53\linewidth}rr@{}}
\toprule
Gen & Change & Score & $\Delta$ \\
\midrule
0 & seed: scaled return surprise & 0.191 & --- \\
1 & VT: median demeaning & 0.323 & +0.132 \\
2 & VT: sign-dependent scaling & 0.479 & +0.155 \\
3 & VT: range scaling (base) & 0.492 & +0.014 \\
4 & gap-exhaustion fade (no tree) & 0.495 & +0.002 \\
\bottomrule
\end{tabular}
\caption{A four-generation lineage. VT: resolved VariantTree search; Score: Eq.~\ref{eq:score}; $\Delta$: gain over the parent. Scores and gains are rounded independently.}
\label{tab:case-study-trajectory}
\end{table}

Generation~2 conditions intraday surprise on overnight movement (Listing~\ref{lst:gen2-vt-winner}). Here \texttt{s} and \texttt{o} are the demeaned intraday and overnight components, and \texttt{p} controls scaling. The winner boosts \texttt{s} when signs agree and attenuates it when they disagree, treating agreement as confirmation and disagreement as noise. Both conditions belong to the same selected implementation, with multipliers $1+0.5p$ and $1-p$ controlling their respective effects. The score rises to 0.479.

\begin{lstlisting}[caption={Selected generation-2 fragment.},label={lst:gen2-vt-winner},language=Python,basicstyle=\footnotesize\ttfamily,columns=fullflexible]
s = pl.col('intraday_surprise')
o = pl.col('idio_overnight')
(pl.when(s * o < 0).then(s * (1 - p))
   .when(s * o > 0).then(s * (1 + 0.5 * p))
   .otherwise(s))
\end{lstlisting}

Generation~3 inherits this fragment and adds range-expansion scaling, retaining the baseline implementation after local search. Here ``baseline'' refers to the newly proposed generation-3 code, which already incorporates the earlier selected changes. A subsequent gap-exhaustion revision raises the score to 0.495. The two largest gains arise from alternative implementations, while the later baseline-preserving winner shows that useful variation need not replace the proposed fragment every time. Selected code becomes the starting point for further refinement, allowing implementation-level gains to accumulate across generations.

\section{Conclusion}
\label{sec:conclusion}
Fertility-aware lineage selection and Joint VariantTree Search address complementary decisions in LLM-guided factor evolution: which parent to extend and how to resolve its revisions. Across 40 seeds, every endpoint improves, and removing either component lowers evolution scores and portfolio returns. The full method achieves the highest annualized returns among compared methods in CSI300 and CSI500. The analysis links these gains to execution-guided implementation choices and concrete inheritance across generations.

\label{content:lastpage}

\section*{Limitations}
\label{sec:limitations}
LLM API costs and computational limits restrict each experimental configuration to one evolution run per seed and one LightGBM fit per annual rolling window, without repeated runs under different random seeds. The reported seed-level intervals summarize variation across the selected factors, not variability across repeated evolution or model-training runs.

\section*{Ethical Considerations}
This study does not offer investment recommendations. Any distribution of market data must respect its license.

\bibliography{references}
\clearpage
\appendix

\section{VariantTree Prompt Excerpts}
\label{app:prompts}
The declaration interface in Section~\ref{sec:variant-tree} is specified through prompts containing initial and selected programs, evaluation metrics, and evolution history. The response includes analysis, an improvement idea, an exact SEARCH/REPLACE edit, numerical ranges, and a VariantTree declaration. The excerpts below describe the general interface and the focused, single-fragment proposal protocol.

\subsection{General Declaration Template}
The general template first explains when a structural declaration is useful:
\begin{lstlisting}[style=promptExcerpt]
    ###VariantTree: (OPTIONAL) If your improvement idea involves a code fragment where multiple structural implementations are worth comparing, define a VariantTree JSON to let the local optimizer search across code structures. This is useful when you have an idea (e.g., "use a momentum-based signal") but multiple valid implementations exist (e.g., EMA vs SMA vs WMA).
\end{lstlisting}

The intervening JSON schema defines \texttt{fragments}, each with an \texttt{id}, \texttt{code\_block}, and \texttt{variants}. Each variant contains its \texttt{id}, replacement \texttt{code}, \texttt{sub\_choices}, and \texttt{extra\_params}. A subchoice maps a named placeholder to alternatives, each with an identifier and code string. A numerical range specifies \texttt{type}, \texttt{low}, and \texttt{high}. The following guidelines connect these fields to conditional search:
\begin{lstlisting}[style=promptExcerpt]
    VariantTree Guidelines:
    - code_block MUST exactly match a code snippet in your ###Code changes output
    - Each fragment needs at least 2 variants (different structural implementations of the same idea)
    - Maximum 3 fragments, 5 variants per fragment
    - sub_choices: use {{placeholder}} in variant code for sub-expressions with multiple options
    - extra_params: variant-specific parameters (searched only when that variant is selected)
    - The optimizer will jointly search structure choices + parameters using Bayesian optimization
    - Use VariantTree when the STRUCTURE of code matters, not just parameter values
    - Do NOT use VariantTree for simple parameter tuning (use ###Parameters instead)
\end{lstlisting}

The declaration gives the optimizer a family of replacement code strings and subexpressions. The builder resolves a structural selection before complete-program AST validation checks its syntax. The ordinary parameter dictionary independently supplies numeric tuning dimensions. Thus the template specifies the choices to be evaluated, while construction and execution determine whether a choice is usable.

\subsection{Single-Fragment Proposal Prompt}
The proposal prompt focuses each local VariantTree search on one program fragment, with two or three implementation alternatives and at most one binary subchoice:
\begin{lstlisting}[style=promptExcerpt]
VariantTree protocol:
- Return exactly 1 focused fragment and 2-3 total variants. Keep the current/base implementation as a real fallback and add only local alternatives for the same hypothesis.
- Use at most one binary sub-choice in the entire tree. Its id must be unique to its owning variant; never reuse a sub-choice id across variants. `extra_params` MUST be empty for every variant; put numeric search dimensions in `###Parameters`.
- `code_block` must be an exact contiguous substring of the finalized REPLACE text, including whitespace and line breaks. Each variant must replace that same block completely and execute on its own.
- Keep the standalone replacement competitive, readable, and inheritable; the core idea must not exist only in temporary variants. Preserve semantic intent, inputs, output scale, and finite cross-year/cross-sectional coverage.
- Use stable Polars expressions and guard division, log, sqrt, null, and Inf domains. Avoid Python UDFs, undefined columns, sparse event-only masks, and branches that nullify most rows; retain a finite fallback when filtering is needed.
- Keep all instructions and alternatives general-purpose. Do not mention a named factor, benchmark, dataset, file, or round, and do not add a rule for one test case.
\end{lstlisting}

The smaller declaration keeps structural exploration focused on one fragment while retaining joint numerical optimization. Exact source matching, explicit \texttt{parameters.get} defaults, and preservation of ordinary parameter declarations connect the edited program to Phase1 and Phase2. Standalone defaults define the first evaluation; numerical ranges define subsequent search.

\section{Implementation and Selector Details}
\label{app:selector}
\paragraph{Proposal protocol.}
The prompt requests three ideas per selected parent; each proposal specifies an edited program and local implementation choices. The local-search decomposition in Section~\ref{sec:joint} covers 3,359 admitted proposals with VariantTree evaluations; Appendix~\ref{app:trials} defines the comparison subsets.

\paragraph{Local search bounds.}
Each proposal has at most 40 unique Phase2 executions; finite domains within this budget are enumerated, and larger domains are sampled by TPE. Offline pooling uses the thresholds specified in Section~\ref{sec:impl}.

\paragraph{Lineage features and iteration counts.}
Equation~\eqref{eq:fertility} defines fertility from three standardized chain features. For a root-to-parent chain of depth $d$ with scores $q_i=S(p_i)$, let $h$ and $\ell$ be the earliest indices of the maximum and minimum scores. The three terms are
\[
\begin{aligned}
z_{\mathrm{sust}}&=z(-(d-h)),\\
z_{\mathrm{recov}}&=z\!\left(\frac{q_d-q_\ell}{\max(d-\ell,1)}\right),\\
z_{\mathrm{qual}}&=z\!\left(\frac{1}{d+1}\sum_{i=0}^{d}q_i\right),
\end{aligned}
\]
where each $z$ standardizes over all programs in that seed's archive at the selection step, using the population standard deviation. The divisor is one if fewer than two observations exist or the standard deviation is at most $10^{-12}$.

For the reuse discount, let $v_p$ count distinct discovery iterations producing stored direct children of $p$. Define recorded age as $a_p=\max(0,t_{\mathrm{last}}-t_{\mathrm{birth},p}+1)$ and remaining iterations as $n_p=\max(0,a_p-v_p)$, where the two timestamps are the last recorded and parent-birth iterations. Equation~\ref{eq:selector} then uses $u_p=\max(0,v_p-n_p/3)$. Several children in one iteration contribute separately to Bernoulli evidence but only once to $v_p$. Ties in priority are resolved by posterior mean, prior mean, and program identifier.

\section{Empirical Drift and Retained Records}
\label{app:local}
\begin{figure}[!t]
\centering
\includegraphics[width=\columnwidth]{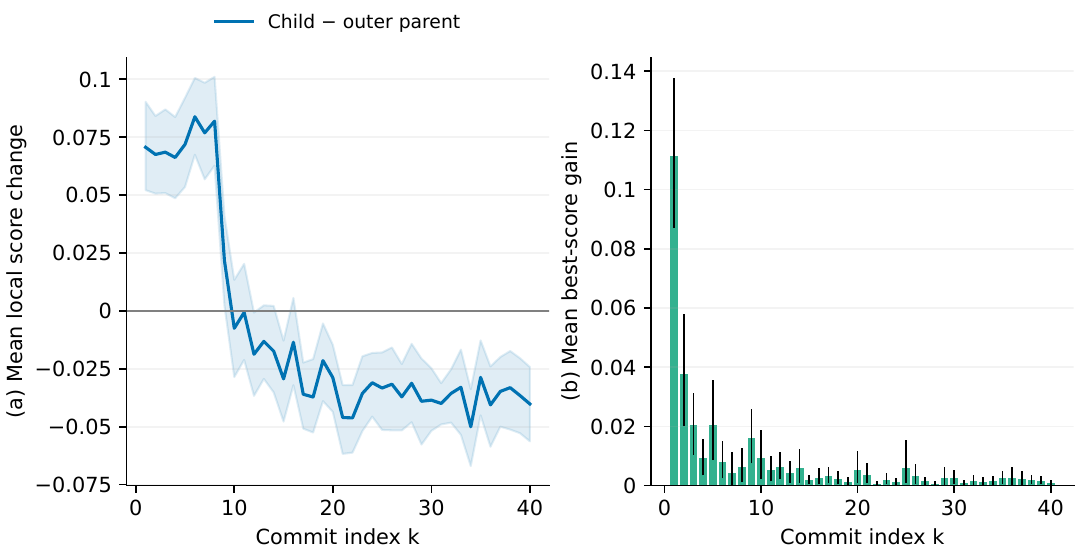}
\caption{Local changes and record gains. Left: admitted-child mean score change relative to the selected parent, with a pointwise seed-level bootstrap interval. Right: mean retained-record gain at each aligned commit position, including zero-gain and empty batches. Both panels use commit order, not outer genealogy depth.}
\label{fig:local}
\end{figure}
The two panels answer different questions about the same evolution. Child--parent differences measure the immediate effect of admitted proposals, whereas record gains measure what improves the best score already available to a tree. The former mean is negative at $k=10$--40; the latter is positive at all 40 aligned positions. Only 331/1,600 actual commits refresh a record, and 1,269 have zero gain. Thus positive mean progress at a position can arise from a subset of seeds even when most batches produce no record. Retention guarantees nonnegative increments, but the observed positive increments require new best programs.

\section{Program Evolution Terrain}
\label{app:landscape}
The terrain summarizes the locations and ancestry of 6,648 programs: 40 roots and 6,608 admitted children. Its horizontal representation is constructed independently of fitness. TF--IDF features of ASTs and parameter values pass through SVD, with up to 64 components, and t-SNE \citep{vandermaaten2008visualizing}. Scores, tree identity, and generation are excluded from these inputs. Forty roots occupy 39 coordinates without artificial jitter. The distances in Section~\ref{sec:joint} use a shared TF--IDF representation fitted to all programs before projection. They compare pairs of seeds, pairs of best descendants, and each seed with its own best descendant.

The vertical surface adds a smoothed view of fitness to these coordinates. For Gaussian weights $w_j(x)$, it estimates negative score as
\[
H(x)=\frac{\sum_j w_j(x)(-S(p_j))}{\sum_j w_j(x)}.
\]
Lower surface values indicate higher estimated scores. Markers and ancestry routes use these estimated heights.

The surface is a visualization of neighborhoods and ancestry; quantitative progress is assessed from program scores.

\paragraph{Signal-space dispersion.}
Figure~\ref{fig:main-results}(c) uses metric MDS on pairwise distances $1-|\rho|$ between factor signals from 2017--2024, for three CSI300 collections, each reduced to 40 factors by correlation screening. Each collection is embedded independently in two dimensions and centered without rescaling. For coordinates $x_i$ and centroid $\bar x$, radius of gyration is $\mathrm{RoG}=\sqrt{N^{-1}\sum_i\|x_i-\bar x\|^2}$. Larger RoG indicates greater dispersion within that embedding, and thus a richer and less redundant factor set. Independent fits have no common orientation, so the overlay compares within-collection spread rather than distances between methods' points.

\section{Evaluation Details}
\label{app:provenance}
The following details describe seed initialization, evolution-history alignment, proposal classification, and portfolio metrics.

\paragraph{Evolution-history alignment.}
The comparison pairs histories by their 40 seed identifiers; endpoint statistics use each history's last observation.

\subsection{Language-Model Comparison}
\label{app:llm}
\begin{figure}[!t]
\centering
\includegraphics[width=\linewidth]{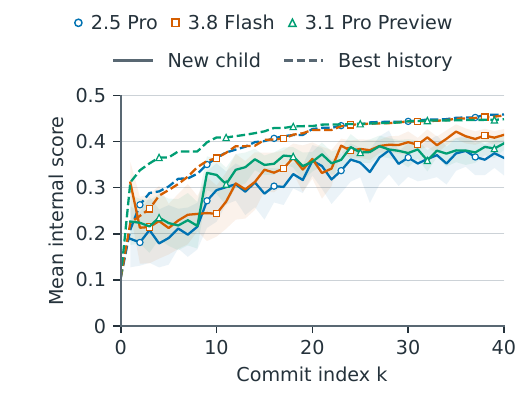}
\caption{LLM comparison on 40 shared factors. Solid: admitted-child mean scores; dashed: mean best scores. Bands: pointwise 95\% seed-level bootstrap intervals for child means.}
\label{fig:models}

\end{figure}

The three model runs share the 40 seeds with identical initial scores and 1,600 completed iterations each; minor evaluator settings differ across runs. Figure~\ref{fig:models} shows their trajectories. All 40 seeds improve under each model, with comparable evolution curves and endpoint distributions across the three models, consistent with observations in \citet{yi2026alphaschema}.

\subsection{Seed Initialization Details}
\label{app:seed-initialization}
The 40 seeds are distributed by source-report publication month as follows: September 2022 (1), October 2022 (5), November 2022 (6), January 2023 (10), February 2023 (7), March 2023 (7), and May 2023 (4). Section~\ref{sec:case-study} presents a scaled return-surprise seed and its complete illustrative trajectory.

\begin{table*}[t]
\centering
\begingroup\scriptsize\setlength{\tabcolsep}{3pt}
\resizebox{0.9\linewidth}{!}{%
\begin{tabular}{@{}l*{5}r@{\hspace{4.5pt}\vrule width 0.8pt\hspace{4.5pt}}*{5}r@{}}
\toprule
 & \multicolumn{5}{c@{\hspace{4.5pt}\vrule width 0.8pt\hspace{4.5pt}}}{CSI300} & \multicolumn{5}{c}{CSI500} \\
\cmidrule(lr){2-6}\cmidrule(l){7-11}
Method / pool & IC & AR & $|$MDD$|$ & IR & SR & IC & AR & $|$MDD$|$ & IR & SR \\
\midrule
Lineage-only / Top-3 & 0.0376 & 16.24 & 28.09 & 1.5568 & 0.7523 & 0.0255 & 4.74 & 37.31 & 0.9588 & 0.2120 \\
Lineage-only / Top-5 & 0.0345 & 17.15 & 27.74 & 1.6676 & 0.7974 & 0.0277 & 5.03 & 32.94 & 0.9758 & 0.2276 \\
VariantTree-only / Top-3 & 0.0393 & 17.56 & 27.43 & 1.6008 & 0.7882 & 0.0258 & 4.47 & 40.51 & 0.8388 & 0.1948 \\
VariantTree-only / Top-5 & 0.0380 & 17.53 & 29.01 & 1.5927 & 0.7834 & 0.0252 & 4.74 & 39.73 & 0.8799 & 0.2054 \\
\ours{} / Top-3 & 0.0412 & 20.08 & 26.70 & 1.8867 & 0.9198 & 0.0334 & 6.10 & 35.84 & 1.1058 & 0.2776 \\
\ours{} / Top-5 & \textbf{0.0427} & \textbf{21.02} & \textbf{26.28} & \textbf{2.0493} & \textbf{0.9748} & \textbf{0.0397} & \textbf{6.44} & \textbf{32.82} & \textbf{1.1280} & \textbf{0.2927} \\
\bottomrule
\end{tabular}}
\endgroup
\caption{Pool size for the component ablations, January 2017--December 2024. Top-3/Top-5 take three/five factors from each seed's deduplicated pool (Section~\ref{sec:portfolio}). Generated factors augment Alpha158 for LightGBM; AR and absolute MDD are percentages. Bold: best in column.}
\label{tab:pool-results}
\end{table*}

\subsection{Execution Coverage and Structural Comparisons}
\label{app:trials}
\paragraph{From iterations to admitted executions.}
The 1,600 iterations comprise 1,526 productive batches and 74 empty or failed batches, producing 6,608 admitted programs. The VariantTree search analysis covers 3,359 admitted proposals, of which 3,357 declare nonempty trees. Their 134,322 unique Phase2 executions comprise 132,656 successes and 1,666 failures. These counts characterize VariantTree search execution for admitted proposals.

\paragraph{Implementation categories.}
All 3,357 trees contain one fragment. A baseline variant preserves the fragment's exact \texttt{code\_block}; an alternative changes it. We use exact code equality, including whitespace, rather than the branch name \texttt{base}. A unique baseline is identifiable in 3,141 trees. Winners comprise 1,424 alternative implementations, 1,285 baseline-preserving implementations, 464 Phase1-only admissions, 184 unresolved cases, and two proposals without trees. This classification distinguishes implementation changes from parameter-only improvements.

\paragraph{Within-proposal comparison.}
The within-proposal comparison uses successful unique Phase2 trials with an identifiable baseline and observations in both categories. The resulting 3,085 candidates span all 40 seeds. Their child-weighted mean best-alternative minus best-baseline score is $-0.0039$, with seed-level bootstrap interval [$-0.0088$, $0.0008$]; alternatives score higher in 1,552 pairs and lower in 1,533. Neither category dominates, so per-proposal selection, rather than a uniform preference for alternatives, drives the joint-search gain. Each category includes its evaluated numerical settings and adaptive trial allocation. Phase1 is excluded from this trial-to-trial comparison.

\subsection{Portfolio Protocol and Metric Definitions}
\label{app:portfolio}
Table~\ref{tab:table_main_result} and Figure~\ref{fig:main-results}(a,b) evaluate wealth and predictions over January 3, 2017--December 31, 2024, with 1,943 wealth observations per strategy. \ours{} Top-3 and Top-5 take the three or five highest-scoring factors from each seed's deduplicated pool (Section~\ref{sec:portfolio}); FE uses Top-5. The LSTM baseline adds LSTM-extracted temporal features to Alpha158 in LightGBM. Alpha158 is the Qlib feature baseline \citep{yang2020qlib}; consistent market universes and metric definitions support comparison \citep{hou2020replicating}.

Let $V_0,\ldots,V_{N-1}$ denote net wealth observations, $W_t=V_t/V_0$, and $D=252$, with $N=1{,}943$. For $t=1,\ldots,N-1$, define $r_t=V_t/V_{t-1}-1$ and, for market-index wealth $B_t$, relative wealth $Q_t=V_t/B_t$ with $q_t=Q_t/Q_{t-1}-1$. The metrics are
\begin{align*}
C_t &= W_t-1,\\
\mathrm{AR} &= W_{N-1}^{D/(N-1)}-1,\\
|\mathrm{MDD}| &= \max_t\left(1-\frac{W_t}{\max_{0\leq u\leq t}W_u}\right),\\
\mathrm{IR} &= \frac{(Q_{N-1}/Q_0)^{D/(N-1)}-1}{\sqrt{D}\,\operatorname{sd}(0,q_1,\ldots,q_{N-1})},\\
\mathrm{SR} &= \frac{W_{N-1}^{D/N}-1}{\sqrt{D}\,\operatorname{sd}(0,r_1,\ldots,r_{N-1})}.
\end{align*}
Standard deviations use one degree of freedom, and the risk-free rate is zero. AR and the IR numerator annualize over the $N-1$ inter-observation intervals; SR includes the initial zero return and uses $N$ in its geometric annualization, and the IR denominator likewise includes the initial zero relative return. Figure~\ref{fig:main-results}(a,b) plots $100C_t$, cumulative net strategy return. All methods use the same benchmark within each market when computing IR.

\begin{samepage}
IC and RankIC are daily cross-sectional Pearson and Spearman correlations. ICIR and RankICIR divide their means by daily sample standard deviations without annualization.

\section{Pool-Size Comparison}
\label{app:backtest-results}
Table~\ref{tab:pool-results} compares Top-3 and Top-5 pools for Lineage-only, VariantTree-only, and \ours{} in both markets, under the protocol of Section~\ref{sec:portfolio}. Within each market, \ours{} has the highest IC, AR, IR, and SR at both pool sizes, so its advantage over the single-component variants does not depend on pool size.

\end{samepage}

\end{document}